\documentclass[11pt,a4paper]{article}
\usepackage[T1]{fontenc}
\usepackage[utf8]{inputenc}
\usepackage{lmodern}
\usepackage[margin=25mm]{geometry}
\usepackage[numbers,sort&compress]{natbib}
\usepackage{authblk}

\usepackage{microtype}
\usepackage{amsmath,amssymb,amsthm}
\usepackage{booktabs,tabularx,multirow}
\usepackage{graphicx}
\usepackage{xcolor}
\usepackage{tikz}
\usepackage[hidelinks]{hyperref}
\usepackage{url}
\graphicspath{{figures/}}

\newcommand{\papertitle}{Catalytic P systems with one catalyst\\ are computationally complete}
\hypersetup{pdftitle={Catalytic P systems with one catalyst are computationally complete}}

\newif\ifanonymous
\ifdefined\anonymousbuild\anonymoustrue\fi
\ifanonymous\else\hypersetup{pdfauthor={Petr Sosík}}\fi

\theoremstyle{plain}
\newtheorem{theorem}{Theorem}[section]
\newtheorem{lemma}[theorem]{Lemma}
\newtheorem{proposition}[theorem]{Proposition}
\newtheorem{corollary}[theorem]{Corollary}
\newtheorem*{theoremone}{Theorem 1}
\theoremstyle{definition}
\newtheorem{definition}[theorem]{Definition}
\newtheorem{example}[theorem]{Example}
\newtheorem{remark}[theorem]{Remark}

\newcommand{\N}{\mathbb{N}}
\newcommand{\Sset}{\mathcal{S}}
\newcommand{\Prog}{\mathcal{P}}
\newcommand{\Ps}{\mathit{Ps}}
\newcommand{\DEC}{\mathrm{DEC}}
\newcommand{\INC}{\mathrm{INC}}
\newcommand{\PAD}{\mathrm{PAD}}
\newcommand{\ch}[2]{\langle #1,#2\rangle}

\title{\papertitle}
\ifanonymous
\author{Anonymised for review}
\else
\author[1,2]{Petr Sosík}
\affil[1]{Institute for Research and Applications of Fuzzy Modeling, University of Ostrava, 30.~dubna 22, 701~03 Ostrava, Czech Republic}
\affil[2]{Silesian University in Opava, Faculty of Philosophy and Science, Institute of Computer Science, Bezručovo nám.~13, 746~01 Opava, Czech Republic}
\fi
\date{\today}

\begin{document}
\maketitle
\begin{abstract}
We show that catalytic P systems with one membrane and a single catalyst, working in the maximally parallel mode and taking results from halting computations, generate every recursively enumerable set of vectors of natural numbers. This settles a question that has been open since two catalysts were shown to suffice, and it refutes the conjecture that one catalyst is not enough. The proof simulates no zero test. It combines a decrement that blocks on an empty counter, in the spirit of the known simulation of partially blind register machines, with two new ingredients. An object with a non-cooperative rule $U \to UV$ emits one object in every step, so a population of such objects adds its own size to a counter in every step. Two populations that are created together and destroyed with a controlled delay yield an exact product of two counter values. Completeness then follows from the theorem of Matiyasevich, Robinson, Davis and Putnam. As a consequence, it is undecidable whether a P system with one catalyst has a halting computation, and one catalyst is the optimal number.
\end{abstract}


\section{Introduction}\label{sec:intro}

Catalytic P systems are the original model of membrane computing with symbol objects~\cite{paun2000computing}. Objects evolve by non-cooperative rules $a \to v$ and by catalytic rules $ca \to cv$, where the catalyst $c$ takes part in the rule and is reproduced. All objects that can evolve do so in every step, and the result is read off when the system halts.

The number of catalysts needed for computational completeness has been studied for more than twenty years. Without catalysts only semilinear sets are generated~\cite{freund2020derivation}. The first completeness proof used catalysts together with priorities~\cite{paun2000computing}. Priorities were then shown to be unnecessary~\cite{sosik2003priorities}, and two catalysts in a single membrane were shown to suffice~\cite{freund2005two}.

The case of one catalyst stayed open and has been called one of the most challenging problems of the area~\cite{freund2013obtain,alhazov2021one}. The following was known.
\begin{itemize}
\item Purely catalytic systems with one catalyst generate exactly the semilinear sets~\cite{ibarra2004catalytic}.
\item Systems with one catalyst simulate partially blind register machines~\cite{freund2015power}, a model that goes back to the partially blind counter machines of~\cite{greibach1978remarks}, hence generate non-semilinear sets of vectors; it was conjectured that they are not computationally complete~\cite{freund2005two,freund2015power}.
\item One catalyst becomes complete with additional control, such as priorities, label selection or special derivation modes~\cite{freund2013obtain,alhazov2021one,alhazov2021variants}.
\item Deterministic catalytic systems accept only semilinear sets, for any number of catalysts~\cite{ibarra2006deterministic}.
\end{itemize}
We answer the question positively.

\begin{theoremone}
For every recursively enumerable set $\Sset \subseteq \N^k$ there is a catalytic P system $\Pi$ with one membrane and one catalyst, working in the maximally parallel mode, such that the results of its halting computations are exactly the elements of $\Sset$.
\end{theoremone}

The proof does not simulate register machines, and it needs no zero test during a computation. By the theorem of Matiyasevich, Robinson, Davis and Putnam~\cite{davis1961decision,matiyasevich1970enumerable}, every recursively enumerable set is a projection of the set of solutions of a finite system of equations of the forms $v = 1$, $v = v' + v''$ and $v = v' \cdot v''$ (Lemma~\ref{lem:normal}). A system with one catalyst can therefore generate the set by guessing values of the variables and checking every equation. Three ingredients make this possible.
\begin{enumerate}
\item \textbf{Counters with a final zero test.} Counters can be incremented, and decremented by the catalyst; a decrement of an empty counter blocks the computation. Counters cannot be tested for zero during a computation, but leftover objects prevent halting, so every counter is tested for zero once, at the end. This suffices to guess the values of the variables and to check the equations $v = 1$ and $v = v' + v''$. This part is close in spirit to the simulation of partially blind register machines in~\cite{freund2015power}.
\item \textbf{Accumulation.} An object $U$ with the non-cooperative rule $U \to UV$, which we call an emitter, produces one $V$ in every step. A population of emitters therefore adds its size to a counter in every step, in parallel with everything else. Sequential models such as partially blind register machines have no such operation.
\item \textbf{Exact multiplication.} Two populations of $z$ emitters each are created together and destroyed one object at a time at the same rate, the second one after a delay proportional to $y$. Their total emissions then differ by $c \cdot y \cdot z + c' \cdot z$, where $c$ and $c'$ are constants of the construction. Subtracting $c' \cdot z$ and comparing the rest with $c \cdot x$ by decrements checks $x = y \cdot z$ exactly, using only the final zero test.
\end{enumerate}

A natural intuition behind the conjecture is that a single catalyst is a sequential bottleneck, so that one-catalyst systems can do no more than partially blind machines. The intuition is right about the catalyst but not about the non-cooperative rules. Earlier simulations used them only for bookkeeping; here the emitters do arithmetic in parallel, and the catalyst only schedules it. A similar route was taken for signaling P systems in~\cite{li2005signaling}.

The result fits known facts about related models. Petri nets extended with reset, transfer or doubling arcs have an undecidable reachability problem, although problems such as termination remain decidable for many of these extensions~\cite{dufourd1998reset}. Likewise, the existence of an infinite computation is decidable for catalytic P systems~\cite{busi2007divergence}, while generation by halting, which under maximal parallelism is closer to reachability than to termination, turns out to be universal already with one catalyst.

Section~\ref{sec:prelim} fixes the model. Section~\ref{sec:programs} introduces an intermediate model, timed partially blind counter programs with emitters. Sections~\ref{sec:psystem} and~\ref{sec:correctness} simulate such programs by P systems with one catalyst. Section~\ref{sec:product} constructs the product gadget, and Section~\ref{sec:main} proves Theorem~1 and its consequences. Section~\ref{sec:example} gives a concrete system for the squares and reports computer checks. Section~\ref{sec:discussion} lists open problems.

The paper was prepared with the aid of the large language model Claude Fable 5.2 (November 2026) which constructed the original proofs and performed their complete verification in Lean~4. The paper then underwent several rounds of revision through the collaboration of the author and the model. The author has carefully verified the whole content and assumes full responsibility for it.

\section{Preliminaries}\label{sec:prelim}

We write $\N$ for the natural numbers including $0$. A multiset over an alphabet $A$ is a mapping $A \to \N$, written as a string; $|u|_a$ is the number of copies of $a$ in $u$.

\begin{definition}\label{def:psystem}
A catalytic P system with one membrane and one catalyst is a tuple $\Pi = (O, c, w, R)$, where
\begin{itemize}
\item $O$ is a finite alphabet and $c \in O$ is the catalyst;
\item $w$ is a multiset over $O \setminus \{c\}$, the initial contents of the membrane besides the single catalyst;
\item $R$ is a finite set of non-cooperative rules $a \to v$ and catalytic rules $ca \to cv$, where $a \in O \setminus \{c\}$ and $v$ is a multiset over $O \setminus \{c\}$, possibly empty (written $\lambda$).
\end{itemize}
\end{definition}

A configuration is a multiset $C$ over $O \setminus \{c\}$; the catalyst is always present in exactly one copy and is not recorded. A multiset $\rho$ of rules is applicable to $C$ if the left-hand sides of its rules fit into $C$ together and $\rho$ contains at most one catalytic rule. It is maximal if no rule of $R$ can be added to $\rho$ so that the result is still applicable. A step $C \Rightarrow C'$ applies a maximal applicable multiset of rules: the left-hand sides are removed and the right-hand sides are added.

A configuration is halting if no rule is applicable to it. A computation from a configuration $C$ is a maximal sequence $C = C_0 \Rightarrow C_1 \Rightarrow \cdots$, that is, one that is infinite or ends in a halting configuration; a computation of $\Pi$ is a computation from $w$. We call $C_t$ the configuration at time $t$, and step $t$ the step from $C_t$ to $C_{t+1}$. An object is present at time $t$ if it occurs in $C_t$. The result of a halting computation is the vector of the numbers of non-catalyst objects in its last configuration, and $\Ps(\Pi)$ is the set of results of all halting computations of $\Pi$.

We call a symbol $a \ne c$ \emph{inert} if it has no rule, \emph{static} if it has only catalytic rules, and \emph{dynamic} if it has at least one non-cooperative rule. The whole paper rests on the following reading of maximal parallelism.

\begin{lemma}\label{lem:maxpar}
The steps from a configuration $C$ are exactly the ones obtained as follows.
\begin{enumerate}
\item Either no catalytic rule is used, which is possible if and only if $C$ contains no static object, or exactly one catalytic rule is applied to one object of $C$.
\item Every other copy of every dynamic symbol is rewritten by one of its non-cooperative rules.
\item All other objects stay unchanged.
\end{enumerate}
\end{lemma}

\begin{proof}
If a copy of a dynamic symbol were left unused, one of its non-cooperative rules could be added, so item~2 holds in every maximal multiset. Assume item~2 and that no catalytic rule is used. Then the unused objects are inert or static, so a rule can be added exactly when a static object is present. If one catalytic rule is used, no second one can be added, and by item~2 no non-cooperative rule can be added either.
\end{proof}

In particular, a dynamic symbol that also has a catalytic rule is rewritten in every step, and at most one object in the whole system is rewritten by the catalyst.

\begin{theorem}[Matiyasevich, Robinson, Davis, Putnam~\cite{davis1961decision,matiyasevich1970enumerable}]\label{thm:mrdp}
A set $\Sset \subseteq \N^k$ is recursively enumerable if and only if there are polynomials $P$ and $Q$ with coefficients in $\N$ such that $a \in \Sset$ holds exactly when $P(a, u) = Q(a, u)$ for some vector $u$ of natural numbers.
\end{theorem}

\begin{lemma}[normal form]\label{lem:normal}
For every recursively enumerable set $\Sset \subseteq \N^k$ there are variables $v_1, \dots, v_N$ with $N \ge k$ and a finite system $E$ of equations, each of the form $v_i = 1$, $v_i = v_j + v_l$ or $v_i = v_j \cdot v_l$ with not necessarily distinct indices, such that $\Sset$ is the set of all $(g_1, \dots, g_k)$ for which some $g = (g_1, \dots, g_N) \in \N^N$ with these first $k$ components solves $E$; the variables $v_{k+1}, \dots, v_N$ are auxiliary.
\end{lemma}

\begin{proof}
Take $P$ and $Q$ from Theorem~\ref{thm:mrdp} and let $v_1, \dots, v_k$ stand for the components of $a$. Add a variable $o$ with $o = 1$ and a variable $w$ with $w = w + w$, which forces $w = 0$. Every constant is a sum of copies of $o$, every monomial is a chain of products and every polynomial is a chain of sums; each intermediate value gets a fresh variable. If $p$ and $q$ are the variables for the values of $P$ and $Q$, add the equation $p = q + w$.
\end{proof}

\section{Timed partially blind counter programs with emitters}\label{sec:programs}

The proof of Theorem~1 goes through an intermediate model. It is a partially blind register machine~\cite{freund2015power,greibach1978remarks} in which every instruction has a fixed duration and in which some counters, the emitters, feed other counters in every time step.

\begin{definition}\label{def:program}
A \emph{program} $\Prog$ consists of the following.
\begin{itemize}
\item A finite alphabet of $n \ge 1$ \emph{symbols} from $O$. Each symbol is a \emph{counter symbol} or an \emph{emitter symbol}. A specific counter symbol is called $d$. Each emitter symbol $U$ has a counter symbol $\tau(U) \ne d$ as its \emph{target}.
\item A finite set $\Gamma$ of \emph{output symbols}.
\item A finite set of \emph{blocks} with a successor relation and an initial block $b_0$. Each block is labelled as a \emph{decrement} $\DEC(X)$ for a symbol $X$, of length $L = n + 6$, or a \emph{delay} $\PAD$ of length~$1$, or an \emph{increment} $\INC(S)$ for a multiset $S$, of length~$1$. Several blocks may carry the same label. Blocks are the instructions of the program (similar to labelled instructions of a register machine in~\cite{freund2005two}); executing a block takes as many time steps as its length.
\item Blocks $\DEC(d)$ have no successor and are called \emph{final}. Every other block has at least one successor.
\end{itemize}
\end{definition}

The length $L = n + 6$ of a block $\DEC(X)$ is dictated by the simulation in Section~\ref{sec:psystem}; for the program model itself any fixed length would do. We say counter for a counter symbol and for its objects, and emitter for an emitter symbol and for its objects, when no confusion can arise.

We write $\PAD(k)$ for a chain of $k$ blocks $\PAD$. A \emph{state} $(b, i, \mu)$ consists of a block $b$, an offset $0 \le i <$ length of $b$, and a multiset $\mu$ of counter, emitter and output symbols, the \emph{contents}. The initial state is $(b_0, 0, d)$. A \emph{run} of $\Prog$ is a sequence of states that starts with the initial state, in which each state is obtained from the previous one by one time step. One \emph{time step} from $(b, i, \mu)$ does the following, and all changes take effect together at the end of the step.
\begin{enumerate}
\item If $b = \DEC(X)$ and $i = 0$, one object $X$ is \emph{removed} by the catalyst. If $\mu$ contains no $X$, the run is stuck (there is no next state). At the other $L - 1$ offsets of $\DEC(X)$ nothing is removed.
\item If $b = \INC(S)$, the non-empty multiset $S$ of output, counter and emitter symbols other than $d$ is added.
\item If $b = \PAD$, the program is idle.
\item In every time step, whatever the block, every emitter object in $\mu$ that is not removed in this step \emph{emits}: an emitter $U$ adds one object $\tau(U)$.
\item The offset increases by one. After the last offset of $b$ the run continues at offset~$0$ of a successor of $b$, chosen nondeterministically. After the last offset of a final block the run \emph{ends}.
\end{enumerate}

\noindent\emph{Note:} a run is a notion of the program model, not a computation of the P system $\Pi(\Prog)$ built in Section~\ref{sec:psystem}. A stuck run corresponds to no halting computation: if a block $\DEC(X)$ starts without an object $X$, every computation of $\Pi(\Prog)$ reaches the trap.

A run is \emph{accepting} if it ends with contents that hold output symbols only. Its \emph{output} is the vector of the numbers of output symbols, and $\Ps(\Prog)$ is the set of outputs of all accepting runs.

So counters can be incremented, a decrement blocks on an empty counter, and all counters and emitters must be empty at the end. There is no zero test during a run. Compared with partially blind register machines~\cite{freund2015power,greibach1978remarks}, the only new features are the fixed durations and the emitters.

\begin{lemma}[emission]\label{lem:emission}
An emitter object created in step $s$ and removed in step $r$ emits exactly $r - s - 1$ objects. If a run removes all objects of an emitter symbol $U$, their total emission is the sum of their removal steps minus the sum of their creation steps minus their number.
\end{lemma}

\begin{proof}
The object is in the contents at the beginning of steps $s + 1, \dots, r$. It emits in each of them except the last, where it is removed. The second claim is the sum over all objects of $U$; it does not depend on which object is removed in which block $\DEC(U)$.
\end{proof}

\begin{theorem}[simulation]\label{thm:simulation}
For every program $\Prog$ there is a catalytic P system $\Pi(\Prog)$ with one membrane and one catalyst such that $\Ps(\Pi(\Prog)) = \Ps(\Prog)$.
\end{theorem}

Sections~\ref{sec:psystem} and~\ref{sec:correctness} prove this theorem. Sections~\ref{sec:product} and~\ref{sec:main} show that programs generate all recursively enumerable sets.

\section{The P system of a program}\label{sec:psystem}

Let $\Prog$ be a program with counter and emitter symbols $X_1, \dots, X_n$ in some fixed order. The \emph{delay} of $X_i$ is $D(X_i) = i + 3$, so the delays are the distinct numbers $4, \dots, n + 3$. Recall that $L = n + 6$. The system $\Pi(\Prog) = (O, c, w, R)$ has the following symbols and rules.

\begin{center}
\small
\begin{tabularx}{\linewidth}{>{\raggedright\arraybackslash}p{0.33\linewidth}Xl}
\toprule
Symbols & Rules & Kind \\
\midrule
$\#$ (trap) & $\# \to \#$ & dynamic \\
$m$ & $m \to \#$ and $cm \to c$ & dynamic \\
$h$ & $ch \to cm$ & static \\
each counter symbol $X$ & $cX \to c\ch{X}{1}h$ & static \\
each emitter symbol $U$ & $U \to U\tau(U)$ and $cU \to c\ch{U}{1}h$ & dynamic \\
chain symbols $\ch{X}{j}$ for each counter or emitter symbol $X$ and $1 \le j \le D(X) - 1$ & $\ch{X}{1} \to \ch{X}{2}m$; $\ch{X}{2} \to \ch{X}{3}m$; $\ch{X}{j} \to \ch{X}{j+1}$ for $3 \le j \le D(X) - 2$; $\ch{X}{D(X)-1} \to m$ & dynamic \\
program symbols $p(b,i)$ for each block $b$ and each offset $i$ of $b$ & see below & dynamic \\
output symbols & none & inert \\
\bottomrule
\end{tabularx}
\end{center}

We call the rules $cX \to c\ch{X}{1}h$ and $cU \to c\ch{U}{1}h$ \emph{removals}, and the objects of counter and emitter symbols \emph{base objects}. Since chain symbols have exactly one rule each, their evolution does not depend on anything else.

\begin{lemma}[chains]\label{lem:chains}
If a removal of an object $X$ is applied in step $t$, then $h$ and $\ch{X}{1}$ are present at time $t + 1$. The removal contributes exactly one $m$ to each of the configurations at times $t + 2$, $t + 3$ and $t + D(X)$, and its chain symbols are present exactly at times $t + 1, \dots, t + D(X) - 1$.
\end{lemma}

\paragraph{Blocked offsets.} An offset of a block is either \emph{blocked} or a \emph{hole}. The single offset of $\PAD$ and of $\INC(S)$ is blocked. The holes of $\DEC(X)$ are the offsets $0$, $2$, $3$, $D(X)$, $n + 4$ and $n + 5$; its other offsets are blocked. Write $\beta(b,i) = 1$ if offset $i$ of block $b$ is blocked and $\beta(b,i) = 0$ otherwise. In the rules below, $m^1$ stands for $m$ and $m^0$ for the empty multiset.

\paragraph{Program rules.} Let $b$ be a block of length $|b|$, and let $S(b) = S$ if $b = \INC(S)$ and $S(b)$ empty otherwise.
\begin{itemize}
\item For $i < |b| - 1$ there is the rule $p(b,i) \to p(b,i+1)\, m^{\beta(b,i+1)}$.
\item For every successor $b'$ of $b$ there is the rule $p(b,|b|-1) \to p(b',0)\, m^{\beta(b',0)}\, S(b)$.
\item If $b$ is final, there is the rule $p(b,|b|-1) \to \lambda$ with empty right-hand side.
\end{itemize}

The initial multiset is $w = p(b_0,0)\, m^{\beta(b_0,0)}\, d$. So there is always at most one program symbol. It moves one offset per step whatever the catalyst does, and an $m$ produced by a program rule, a \emph{blocker}, is present exactly at the blocked offsets.

The \emph{intended action} of the catalyst in a step depends only on the program symbol present.

\begin{center}
\small
\begin{tabular}{lll}
\toprule
Position & Blocker present & Intended action of the catalyst \\
\midrule
Offset $0$ of $\DEC(X)$ & no & remove one object $X$ \\
Offsets $2$, $3$ and $D(X)$ of $\DEC(X)$ & no & take the $m$ of the chain: $cm \to c$ \\
Blocked offsets of $\DEC(X)$; $\PAD$; $\INC(S)$ & yes & take the blocker: $cm \to c$ \\
Offset $n + 4$ of $\DEC(X)$ & no & $ch \to cm$ \\
Offset $n + 5$ of $\DEC(X)$ & no & take the $m$ made from $h$: $cm \to c$ \\
No program symbol & no & no catalytic rule \\
\bottomrule
\end{tabular}
\end{center}

\paragraph{Why the construction works.} In every step the catalyst has exactly one job, and an $m$ that it leaves unserved becomes $\#$ (Lemma~\ref{lem:trap}). The only step without such a job is offset~$0$ of a block $\DEC(X)$, and there the static object $d$ forces the catalyst to remove a base object. The other symbols play the following roles.
\begin{itemize}
\item The blocker keeps the catalyst busy at the blocked offsets.
\item The chain certifies which object was removed. Its last $m$ arrives $D(T)$ steps after the removal of an object $T$, and this falls on a hole only for the intended symbol $X$.
\item The object $h$, created by every removal, is a pending obligation. It is static, so the catalyst cannot stay idle while $h$ is present.
\item The first two $m$ of a chain arrive two and three steps after the removal. They make it fatal to serve $h$, or to remove a second object, in the step right after a removal. In a block $\DEC(X)$ the blocker at offset~$1$ occupies the catalyst in that step; outside such a block nothing does, which is the idea behind Lemma~\ref{lem:cleanup}.
\item At offsets $n + 4$ and $n + 5$ no other $m$ is present, so $h$ is turned into $m$ at offset $n + 4$ and that $m$ is served at offset $n + 5$.
\end{itemize}

\begin{center}
\small
\begin{tabularx}{\linewidth}{l*{6}{>{\raggedright\arraybackslash}X}}
\toprule
Offset in $\DEC(X)$ & $0$ & $1$ & $2$ and $3$ & $4$ to $n + 3$ & $n + 4$ & $n + 5$ \\
\midrule
Catalyst serves & removal of $X$, forced by $d$ & blocker & $m$ of the chain & blocker, or the $m$ of the chain at $D(X)$ & $ch \to cm$ & the $m$ made from $h$ \\
\bottomrule
\end{tabularx}
\end{center}

This accounts for the length $L = n + 6$ of $\DEC(X)$.

The system has $n(n + 7)/2 + 4$ symbols, the catalyst included, apart from program and output symbols, and one program symbol for every offset of every block. Only $n + 2$ of its rules are catalytic.

\section{Correctness of the simulation}\label{sec:correctness}

We show that a halting computation of $\Pi(\Prog)$ consists of intended actions only. Call a configuration \emph{clean} if it contains only base objects, output symbols, at most one program symbol and, if that symbol is $p(b,i)$, exactly $\beta(b,i)$ copies of $m$. A clean configuration thus contains no $h$, no chain symbol and no $\#$, and no $m$ unless it is the blocker of the current step. We say that the trap occurs in a computation when $\#$ appears in it.

\begin{lemma}[trap]\label{lem:trap}
\leavevmode
\begin{enumerate}
\item A computation that reaches a configuration containing $\#$ does not halt.
\item If a configuration contains at least two copies of $m$, the next configuration contains $\#$.
\item If a configuration contains exactly one $m$, the next configuration contains $\#$ unless the step applies $cm \to c$.
\end{enumerate}
\end{lemma}

\begin{proof}
The rule $\# \to \#$ keeps $\#$ forever. By Lemma~\ref{lem:maxpar} every copy of $m$ that is not taken by the catalyst is rewritten by $m \to \#$, and the catalyst takes at most one.
\end{proof}

\begin{lemma}[blocked blocks]\label{lem:blocked}
Let $C$ be a clean configuration whose program symbol belongs to a block $\PAD$ or $\INC(S)$. If the next configuration does not contain $\#$, the step applies $cm \to c$, and the next configuration is clean.
\end{lemma}

\begin{proof}
$C$ contains exactly one $m$, so Lemma~\ref{lem:trap} applies. Apart from that, emitters add base objects, and the program rule adds the next program symbol with its blocker and possibly $S$.
\end{proof}

\begin{lemma}[decrements]\label{lem:decrements}
Let $C$ be a clean configuration that contains $d$ and the program symbol $p(b,0)$ of a block $b = \DEC(X)$. Consider a computation from $C$ in which $\#$ never occurs. Then the catalyst performs the intended action in each of the $L$ steps of $b$. In particular $C$ contains an object $X$, exactly one base object is removed, and the configuration after $b$ is clean.
\end{lemma}

\begin{proof}
We number the steps by the offsets $0, \dots, n + 5$. The program symbol is dynamic, so the computation does not halt during $b$.

\emph{Offset $0$.} $C$ contains no $m$ and no $h$, and it contains the static object $d$. By Lemma~\ref{lem:maxpar} a catalytic rule is applied, and only removals are applicable. Let $T$ be the removed object. Suppose $T \ne X$. Then $D(T)$ is an offset between $4$ and $n + 3$ different from $D(X)$, so it is blocked. At offset $D(T)$ the blocker and the $m$ of the chain of $T$ are both present by Lemma~\ref{lem:chains}, whatever happened in between. By Lemma~\ref{lem:trap} the trap occurs, a contradiction. Hence $T = X$.

\emph{Offsets $1$ to $n + 3$.} We show by induction that exactly one $m$ is present at each of these offsets and that the catalyst takes it. Assume this for all earlier offsets. Then the only catalytic rules applied so far are the removal at offset~$0$ and $cm \to c$. The copies of $m$ present are therefore the blocker, at blocked offsets, and the $m$ of the chain of $X$, at offsets $2$, $3$ and $D(X)$. These are exactly the holes in this range, so one $m$ is present, and by Lemma~\ref{lem:trap} the catalyst takes it.

\emph{Offset $n + 4$.} No $m$ is present, no chain symbol is left, and one $h$ is present. Since $h$ is static, a catalytic rule is applied: either $ch \to cm$ or a removal. Suppose it is a removal, of an object $T'$, and let $s$ be this step. At time $s + 1$, which is offset $n + 5$ and a hole, the configuration contains two copies of $h$ and no $m$. Again a catalytic rule is applied in step $s + 1$.
\begin{itemize}
\item If it is $ch \to cm$, then at time $s + 2$ the new $m$ meets the $m$ that the chain of $T'$ produces two steps after the removal.
\item If it is a removal of an object $T''$, then at time $s + 3$ the second $m$ of the chain of $T'$ meets the first $m$ of the chain of $T''$.
\end{itemize}
In both cases two copies of $m$ are present at the same time, and the trap occurs by Lemma~\ref{lem:trap}. This uses only chain symbols, so it does not matter that times $s + 2$ and $s + 3$ lie after $b$, in another block or after the end of the program. Hence the catalyst applies $ch \to cm$ at offset $n + 4$.

\emph{Offset $n + 5$.} The $m$ made from $h$ is the only $m$ present, so the catalyst takes it. After this step there is no $h$ and no chain symbol, and the only $m$ possibly present is the blocker of the next block. The configuration is clean.
\end{proof}

\begin{lemma}[no clean-up without the program]\label{lem:cleanup}
Let $C$ be a clean configuration without program symbol that contains at least one base object. Then no computation from $C$ halts.
\end{lemma}

\begin{proof}
A counter object can only disappear by a removal, and an emitter object reproduces itself until it is removed. A halting computation from $C$ would therefore contain a catalytic step. Let $t$ be the first one. Until then only emitters act, so the configuration at time $t$ is clean and the rule applied in step $t$ is a removal, of an object $T$. At time $t + 1$ an $h$ is present and no $m$, because there is no program symbol and hence no blocker. So a catalytic rule is applied in step $t + 1$. If it is $ch \to cm$, two copies of $m$ are present at time $t + 2$. If it is a removal, two copies of $m$ are present at time $t + 3$. The trap occurs in both cases, by Lemma~\ref{lem:trap}.
\end{proof}

\begin{proposition}\label{prop:intended}
In every halting computation of $\Pi(\Prog)$ the catalyst performs the intended action in every step, and the last configuration contains output symbols only.
\end{proposition}

\begin{proof}
By Lemma~\ref{lem:trap} the trap never occurs. We show by induction that every block starts in a clean configuration. The initial configuration is clean. Blocks $\PAD$ and $\INC(S)$ preserve cleanness by Lemma~\ref{lem:blocked}. By the induction hypothesis the catalyst has performed only intended actions so far, so $d$ has not been removed before a final block starts, and no block creates $d$. Hence $d$ is present when any block $\DEC(X)$ starts, and Lemma~\ref{lem:decrements} applies. The program symbol is dynamic, so a halting computation must lose it, and this happens only by the last rule of a final block. The configuration reached is clean and has no program symbol, so by Lemma~\ref{lem:cleanup} it contains no base object, and then no rule is applicable to it.
\end{proof}

\begin{proof}[Proof of Theorem~\ref{thm:simulation}]
Let a halting computation of $\Pi(\Prog)$ be given. By Proposition~\ref{prop:intended} its sequence of program symbols, together with the removals at offset~$0$ of the blocks $\DEC(X)$, is a run of $\Prog$: by Lemma~\ref{lem:maxpar} every emitter object that is not removed applies $U \to U\tau(U)$ in every step, and the program rules add the multisets $S$. The run is accepting, and its output is the result of the computation.

Conversely, let an accepting run be given. Let the program symbol follow the blocks of the run and let the catalyst perform the intended action in every step. Each of these actions is possible: the object to be removed is present at offset~$0$ because the run is not stuck, and the $m$ or $h$ to be taken is present by Lemma~\ref{lem:chains} and by the definition of blockers. Exactly one $m$ is present whenever the catalyst takes an $m$, and none otherwise, so the trap never occurs. The base objects evolve as the contents of the run. After the final block only output symbols are left, so the computation halts with the output of the run as its result.
\end{proof}

The correspondence between accepting runs and halting computations is one to one.

\section{Exact multiplication}\label{sec:product}

A fixed fragment of a program, the \emph{product gadget}, checks that three counters hold numbers $x$, $y$ and $z$ with $x = y \cdot z$. It uses seven symbols: counters $X$, $Y$, $Z$, $V'$ and $V''$, an emitter $U'$ with target $V'$ and an emitter $U''$ with target $V''$. The seven symbols are distinct and different from $d$. In this section $X$, $Y$ and $Z$ denote these three counter symbols, not arbitrary symbols as in Sections~\ref{sec:programs} to~\ref{sec:correctness}. The second factor $z$ is represented three times, by $z$ objects each of $Z$, $U'$ and $U''$.

\paragraph{Phase 1: shifted destruction.} The phase is a sequence of \emph{periods}. A period consists of three \emph{slots} of $L$ steps each. The control chooses numbers $k_Y$, $k'$ and $k''$ nondeterministically, and in period $j = 1, 2, \dots$
\begin{itemize}
\item slot~1 is $\DEC(Y)$ if $j \le k_Y$, and $\PAD(L)$ otherwise;
\item slot~2 is $\DEC(U')$ if $j \le k'$, and $\PAD(L)$ otherwise;
\item slot~3 is $\DEC(U'')$ if $k_Y < j \le k_Y + k''$, and $\PAD(L)$ otherwise.
\end{itemize}
The phase ends after $\max(k', k_Y + k'')$ periods. A finite control suffices, because it only has to remember which of the three runs of decrements have ended and whether the third has begun.

\begin{figure}[t]
\centering
\begin{tikzpicture}[x=1cm,y=1cm,font=\small,
    on/.style={draw=blue!70!black,thick,fill=blue!15,rounded corners=2pt},
    off/.style={draw=black!30,dashed,rounded corners=2pt}]
  \foreach \k in {0,...,5} \draw[black!25] (\k*2.1,0.35) -- (\k*2.1,-2.55);
  \draw[black!60] (0,0.35) -- (10.5,0.35);
  \foreach \k in {1,...,5} \node[black!70] at (\k*2.1-1.05,0.65) {period \k};
  \foreach \k in {0,1} \draw[on] (\k*2.1+0.06,-0.52) rectangle ++(0.58,0.44);
  \foreach \k in {2,3,4} \draw[off] (\k*2.1+0.06,-0.52) rectangle ++(0.58,0.44);
  \foreach \k in {0,1,2} \draw[on] (\k*2.1+0.76,-1.42) rectangle ++(0.58,0.44);
  \foreach \k in {3,4} \draw[off] (\k*2.1+0.76,-1.42) rectangle ++(0.58,0.44);
  \foreach \k in {0,1} \draw[off] (\k*2.1+1.46,-2.32) rectangle ++(0.58,0.44);
  \foreach \k in {2,3,4} \draw[on] (\k*2.1+1.46,-2.32) rectangle ++(0.58,0.44);
  \node[anchor=east,align=right] at (-0.2,-0.3) {Slot 1: $\DEC(Y)$\\{\footnotesize periods $1$ to $y$}};
  \node[anchor=east,align=right] at (-0.2,-1.2) {Slot 2: $\DEC(U')$\\{\footnotesize periods $1$ to $z$}};
  \node[anchor=east,align=right] at (-0.2,-2.1) {Slot 3: $\DEC(U'')$\\{\footnotesize periods $y+1$ to $y+z$}};
  \draw[black!60,dashed] (0.76,-1.42) -- (0.76,-2.9);
  \draw[black!60,dashed] (5.66,-2.32) -- (5.66,-2.9);
  \draw[<->,black!70] (0.76,-2.9) -- (5.66,-2.9);
  \node at (3.21,-3.25) {$(3y+1)\cdot L$ steps between the $j$-th removal of $U'$ and the $j$-th removal of $U''$};
\end{tikzpicture}
\caption{Schedule of phase~1 for $y = 2$ and $z = 3$; each period has three slots of $L$ steps. Solid boxes are blocks $\DEC(\cdot)$, which remove one object in their first step; dashed boxes are $\PAD(L)$, $L$ blocked steps. The second emitter population is removed $y$ periods and one slot later than the first.}
\label{fig:schedule}
\end{figure}
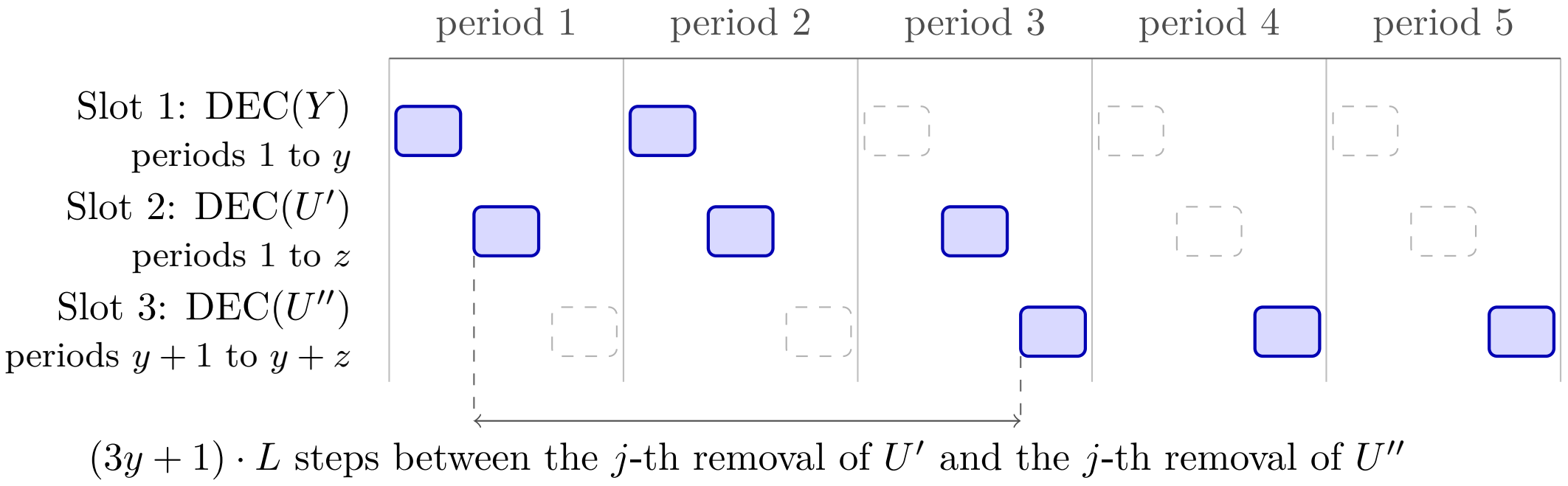

In every period the first slot serves $Y$, the second $U'$ and the third $U''$. The run of decrements for $U''$ starts when the run for $Y$ has ended, so the $j$-th removed object of $U''$ outlives the $j$-th removed object of $U'$ by $y$ periods and one slot (Figure~\ref{fig:schedule}).

Informally, $Y$ serves as a clock. Each period consumes one object of $Y$, so the run of decrements for $U''$ starts $y$ periods after the run for $U'$. The emitters of $U'$ and $U''$ are created in pairs in the same steps, so only their removal steps matter (Lemma~\ref{lem:emission}): each of the $z$ pairs gives $V''$ exactly $3yL + L$ objects more than $V'$. Phase~2 removes this excess: loop~B accounts for $L$ per object of $Z$ and loop~C for $3L$ per object of $X$, so the balance is exact only when $x = y \cdot z$.

\paragraph{Phase 2: comparison.} Three loops follow. The number of iterations of each loop is chosen nondeterministically.

\begin{center}
\small
\begin{tabular}{ll}
\toprule
Loop & One iteration \\
\midrule
A & $\DEC(V')$, then $\DEC(V'')$ \\
B & $L$ times $\DEC(V'')$, then $\DEC(Z)$ \\
C & $3L$ times $\DEC(V'')$, then $\DEC(X)$ \\
\bottomrule
\end{tabular}
\end{center}

A program \emph{contains} the product gadget if it has blocks, with an entry and an exit, such that the sequences of blocks from the entry to the exit are exactly the sequences described above, one for each choice of $k_Y$, $k'$, $k''$ and of the numbers $r_A$, $r_B$, $r_C$ of iterations of the loops. A \emph{passage} is such a sequence, and its \emph{parameters} are these six numbers.

\begin{lemma}[product]\label{lem:product}
Let a program contain the product gadget, and assume the following.
\begin{enumerate}
\item No decrement outside the gadget is a decrement of one of the seven symbols, and no block that can follow the gadget creates objects of these symbols, and no run passes the gadget more than once.
\item Every block $\INC(S)$ creates as many objects of $U'$ as of $U''$.
\item No block $\INC(S)$ creates objects of $V'$ or $V''$.
\item $U'$ and $U''$ are the only emitter symbols whose target is one of the seven symbols.
\end{enumerate}
Let a run enter the gadget with $x$ objects of $X$, $y$ objects of $Y$ and $z$ objects each of $Z$, $U'$ and $U''$. If $x = y \cdot z$, there is exactly one way to pass the gadget after which no object of the seven symbols is left. If $x \ne y \cdot z$, there is none, and the run cannot be accepting.
\end{lemma}

\begin{proof}
Consider a passage after which no object of the seven symbols is left. Every block $\DEC(X)$ removes exactly one object $X$ and is stuck if there is none. Decrements of $Y$, $U'$ and $U''$ occur only in phase~1, so $k_Y = y$ and $k' = k'' = z$. Hence $\DEC(Y)$ is used in periods $1$ to $y$, $\DEC(U')$ in periods $1$ to $z$, and $\DEC(U'')$ in periods $y + 1$ to $y + z$.

Let $t_0$ be the first step of period~1. The $j$-th object of $U'$ is removed in step $t_0 + 3(j - 1)L + L$, and the $j$-th object of $U''$ in step $t_0 + 3(y + j - 1)L + 2L$. By assumption~2 the objects of $U'$ and of $U''$ were created in the same steps. Let $E'$ and $E''$ be the numbers of objects emitted into $V'$ and $V''$ during the whole run. By Lemma~\ref{lem:emission} the creation steps cancel in the difference:
\[
E'' - E' \;=\; \sum_{j=1}^{z}\bigl(3yL + L\bigr) \;=\; L\,z\,(3y+1).
\]
By assumption~1 no decrement has touched $V'$ or $V''$ before phase~2. By assumptions~3 and~4, and since $V'$ and $V''$ differ from $d$, objects of $V'$ and $V''$ are produced only by the emitters $U'$ and $U''$, and nothing is emitted into $X$, $Y$ and $Z$. All objects of $U'$ and $U''$ are gone when phase~2 starts. So $V'$ and $V''$ hold $E'$ and $E''$ objects when phase~2 starts. Let the loops A, B and C run $r_A$, $r_B$ and $r_C$ times. Since $V'$, $Z$ and $X$ end empty, $r_A = E'$, $r_B = z$ and $r_C = x$. Since $V''$ ends empty, $E'' = r_A + L \cdot r_B + 3L \cdot r_C = E' + Lz + 3Lx$. Together with the displayed identity this gives $3Lx = 3Lyz$, that is $x = y \cdot z$.

Conversely, let $x = y \cdot z$. The passage with $k_Y = y$, $k' = k'' = z$, $r_A = E'$, $r_B = z$ and $r_C = x$ is never stuck: in phase~1 every decrement finds an object by the choice of the parameters, and in phase~2 the counter $V''$ holds exactly the $E' + Lz + 3Lx$ objects that the three loops remove. It leaves no object of the seven symbols, and the parameters are forced, so it is the only such passage.

By assumption~1 objects of the seven symbols left after the gadget are never removed, so a run that leaves some cannot be accepting.
\end{proof}

The cases $y = 0$ and $z = 0$ are included. For $z = 0$ nothing is emitted and $x$ must be~$0$.

\section{Main theorem and consequences}\label{sec:main}

\begin{theorem}\label{thm:program}
Let $E$ be a finite system of equations of the forms $v_i = 1$, $v_i = v_j + v_l$ and $v_i = v_j \cdot v_l$ over variables $v_1, \dots, v_N$, and let $k \le N$. There is a program $\Prog_E$ such that $\Ps(\Prog_E)$ is the set of all $(g_1, \dots, g_k)$ for which some $g = (g_1, \dots, g_N) \in \N^N$ with these first $k$ components solves $E$; the variables $v_{k+1}, \dots, v_N$ are auxiliary.
\end{theorem}

\noindent\emph{Construction.} Besides $d$, the program has the following counter and emitter symbols for every equation $e$ of $E$. Every occurrence of a variable gets symbols of its own.

\begin{center}
\small
\begin{tabularx}{\linewidth}{lX}
\toprule
Equation $e$ & Symbols \\
\midrule
$v_i = 1$ & a counter $A(e)$ for $v_i$ \\
$v_i = v_j + v_l$ & counters $A(e)$ for $v_i$, $B(e)$ for $v_j$ and $C(e)$ for $v_l$ \\
$v_i = v_j \cdot v_l$ & the seven symbols of a product gadget: $X(e)$ for $v_i$, $Y(e)$ for $v_j$, and $Z(e)$, $U'(e)$, $U''(e)$ for $v_l$, together with $V'(e)$ and $V''(e)$ \\
\bottomrule
\end{tabularx}
\end{center}

For each variable $v_i$ let $S_i$ be the multiset that contains one copy of every symbol standing for an occurrence of $v_i$, and an output symbol $o_i$ if $i \le k$. The program has three parts.
\begin{enumerate}
\item \textbf{Guessing.} After an initial block $\PAD$ (needed because $b_0$ is a single fixed block, while every loop $\INC(S_i)$ below may be skipped), for $i = 1, \dots, N$ in turn, if $S_i$ is non-empty, the block $\INC(S_i)$ is executed any number of times, possibly zero.
\item \textbf{Checking.} The equations are checked one after another. For $v_i = 1$ the check is the block $\DEC(A(e))$. For a sum it is a loop of $\DEC(A(e))$, $\DEC(B(e))$ followed by a loop of $\DEC(A(e))$, $\DEC(C(e))$, each with a freely chosen number of iterations. For a product it is the product gadget.
\item \textbf{End.} The final block $\DEC(d)$.
\end{enumerate}

\begin{proof}
A multiset $S_i$ is empty only if $i > k$ and $v_i$ occurs in no equation, so the value of such a variable does not matter. Consider an accepting run and let $g_i$ be the number of executions of $\INC(S_i)$, and $g_i = 0$ if $S_i$ is empty. When the checks start, every symbol that stands for an occurrence of $v_i$ has $g_i$ objects. Every symbol has decrements in exactly one check, and no counter or emitter object is left at the end.
\begin{itemize}
\item For $v_i = 1$, one object is removed from $A(e)$, so $g_i = 1$.
\item For a sum, the two loops run $g_j$ and $g_l$ times to empty $B(e)$ and $C(e)$, and they remove $g_j + g_l$ objects from $A(e)$, so $g_i = g_j + g_l$.
\item For a product, Lemma~\ref{lem:product} applies. Its first assumption holds because all blocks $\INC$ precede all checks and every symbol belongs to one check, which is passed once. Its second assumption holds because $U'(e)$ and $U''(e)$ occur once each in $S_l$. Its third assumption holds because $V'(e)$ and $V''(e)$ occur in no multiset $S_i$, and its fourth because the only emitter symbols are the symbols $U'(e')$ and $U''(e')$ of the product gadgets, whose targets $V'(e')$ and $V''(e')$ belong to their own gadgets. So $g_i = g_j \cdot g_l$.
\end{itemize}
Hence $g$ solves $E$, and the output of the run is $(g_1, \dots, g_k)$. Conversely, for a solution $g$, the run that executes $\INC(S_i)$ exactly $g_i$ times can pass every check, by the same counting and by Lemma~\ref{lem:product}, and it is accepting.
\end{proof}

Emitters created during the guessing phase emit during the rest of that phase and during earlier checks. This does no harm, because Lemma~\ref{lem:product} only uses the difference of the two totals over the whole run.

\begin{proof}[Proof of Theorem~1]
By Lemma~\ref{lem:normal} the set $\Sset$ is the projection of the solutions of a system $E$. Theorem~\ref{thm:program} gives a program $\Prog_E$ with $\Ps(\Prog_E) = \Sset$, and Theorem~\ref{thm:simulation} gives the P system $\Pi(\Prog_E)$ with one membrane and one catalyst.
\end{proof}

\begin{corollary}\label{cor:undecidable}
For a catalytic P system $\Pi$ with one membrane and one catalyst it is undecidable whether $\Pi$ has a halting computation, whether $\Ps(\Pi)$ is empty, and whether a given vector belongs to $\Ps(\Pi)$.
\end{corollary}

\begin{proof}
The construction is effective. For a recursively enumerable, non-recursive set $\Sset \subseteq \N$ and a number $a$, the set $\Sset_a$ that equals $\{0\}$ if $a \in \Sset$ and is empty otherwise is recursively enumerable uniformly in $a$. The system for $\Sset_a$ has a halting computation exactly when $a \in \Sset$.
\end{proof}

\begin{remark}[accepting and computing]\label{rem:accepting}
We only sketch these variants. For acceptance, the input $a$ is given as $a_i$ copies of an input symbol $I_i$ in the initial configuration. The symbol $I_i$ is a counter symbol whose removal also creates the multiset $S_i$ (from which the output symbol $o_i$ is omitted) by the rule $cI_i \to c\ch{I_i}{1}h\,S_i$, and the guessing loop for $v_i$ is replaced by a loop of blocks $\DEC(I_i)$. The program model of Section~\ref{sec:programs} is extended accordingly, by decrements whose removal also adds a fixed multiset. The lemmas of Section~\ref{sec:correctness} do not depend on which base objects a removal creates, and the two emitters of a pair are still created in the same step. The system then has a halting computation on input $a$ exactly when $a \in \Sset$. Applied to the graph of a partial recursive function $f$, with the components of the argument given as input and the component of the value guessed and output as in Theorem~\ref{thm:program}, this yields a system all of whose halting computations on input $a$ produce $f(a)$.
\end{remark}

\section{An example and computer checks}\label{sec:example}

\begin{example}[squares]\label{ex:squares}
Take the single equation $x = v \cdot v$ with output variable $x$. The program has the eight counter and emitter symbols $X$, $Y$, $Z$, $U'$, $U''$, $V'$, $V''$ and $d$, so $L = 14$. Guessing uses $\INC(X o)$ and $\INC(Y Z U' U'')$, where $o$ is the output symbol. In our implementation the P system has 1{,}131 symbols besides the catalyst and 1{,}195 rules, 10 of which are catalytic. It generates the set of all squares, a non-semilinear set of numbers.
\end{example}

The proofs above are complete without a computer. Because the result contradicts a conjecture, we also checked the construction mechanically. The checks are finite and are meant as evidence against overlooked cases.

\begin{center}
\small
\begin{tabularx}{\linewidth}{>{\raggedright\arraybackslash}X>{\raggedright\arraybackslash}X>{\raggedright\arraybackslash}X}
\toprule
Check & Scope & Outcome \\
\midrule
Model check of Lemmas~\ref{lem:blocked} to~\ref{lem:cleanup} in an abstraction that forgets all multiplicities of base objects & every alphabet of $n \le 40$ symbols, every block program & after any non-intended catalyst action the trap follows within $n + 3$ steps; no halting configuration is reachable \\
\addlinespace
Exhaustive search of all computations of the product gadget with fixed input & all $y, z \le 2$ and $x \le \max(2, y \cdot z + 1)$; 108{,}198{,}819 nodes of the computation trees & exactly one halting computation if $x = y \cdot z$, none otherwise \\
\addlinespace
Exhaustive search of the generator of triples $(y, z, x)$ & $y, z \le 2$, $x \le 4$; 143{,}509{,}238 nodes & exactly the 9 triples with $x = y \cdot z$ \\
\addlinespace
Search that prunes with Proposition~\ref{prop:intended} & squares up to 36, products up to $4 \cdot 4$, cubes up to 8, products of two factors from $\{2, 3\}$ & exactly the expected sets \\
\bottomrule
\end{tabularx}
\end{center}

In the abstraction of the first check the catalyst may remove any object at any time, and it may stay idle whenever $d$ and $h$ do not forbid it. Every step of the real system is matched by a step of the abstract one, so the outcome holds for all multiplicities. The exhaustive searches enumerate every maximal multiset of rules in every configuration and cut a branch when $\#$ appears, and otherwise only at a bound on the numbers of objects of $V'$ and $V''$, which they need to terminate. In the fixed-input searches every configuration cut by this bound contained an object that no later decrement can remove, so by Proposition~\ref{prop:intended} it has no halting continuation. For these cut branches the exhaustive searches therefore rely on Proposition~\ref{prop:intended}, like the last row of the table.

A second implementation of the simulator and of the compiler, written independently from the text of the construction, reproduced the node counts of all fixed-input searches exactly. The programs and logs are available as supplementary material.

\section{Discussion and open problems}\label{sec:discussion}

One catalyst suffices because maximal parallelism gives non-cooperative rules a power that sequential models lack. An emitter is a counter that is added to another counter in every step. A single catalyst cannot test such counters for zero, but it can schedule their destruction, and the final emptiness condition of the halting mode turns a comparison of two totals into an exact product.

Seen from Petri nets, the result is not surprising. Partially blind counters with a final emptiness check correspond to the reachability problem, and emitters add the size of one place to another place in every step, an affine update of the same kind as the reset, transfer and doubling arcs studied in~\cite{dufourd1998reset}, for which reachability is undecidable. The decidability of divergence for catalytic P systems~\cite{busi2007divergence} and the semilinearity results for purely catalytic~\cite{ibarra2004catalytic} and for deterministic systems~\cite{ibarra2006deterministic} are not affected.

The following questions remain open.
\begin{itemize}
\item \textbf{Purely catalytic systems with two catalysts.} Our proof needs non-cooperative rules: emitters, which act on unboundedly many objects in one step, and the program symbol, the chains and the trap, which provide the timing. It does not transfer to purely catalytic systems, where the two-catalyst case is the open counterpart.
\item \textbf{Small systems.} We made no attempt to save symbols or rules. The size depends on the Diophantine representation and on the length $n + 6$ of the decrements. A direct simulation of register machines with the product gadget, or shorter decrements, may give small universal systems with one catalyst.
\item \textbf{Efficiency.} A check of $x = y \cdot z$ takes a number of steps that grows at least quadratically with the numbers involved, and the route through Diophantine equations is far from any efficient simulation. Nothing is known about the time needed by one-catalyst systems.
\item \textbf{Always-halting and confluent systems.} Our systems guess, and wrong guesses lead to infinite computations. By~\cite{ibarra2006deterministic}, determinism restricts catalytic systems to semilinear sets. It is open what one catalyst can decide when all computations must halt.
\item \textbf{Other models.} The combination of emitters and shifted destruction uses only non-cooperative rules and one sequential resource. It may apply to other variants of P systems in which the one-catalyst problem was open, such as P automata with one catalyst.
\end{itemize}

\bibliographystyle{unsrtnat}
\ifanonymous\else
\section*{Acknowledgements}
This work was supported by the European Union under the project Biography of Fake News with a Touch of AI: Dangerous Phenomenon through the Prism of Modern Human Sciences, no.~CZ.02.01.01/00/23\_025/0008724, via the Operational Programme Jan Ámos Komenský, and under the project REFRESH -- Research Excellence For REgion Sustainability and High-tech Industries, no.~CZ.10.03.01/00/22\_003/0000048, via the Operational Programme Just Transition.
\fi

\bibliography{references}

@article{alhazov2021one,
  author  = {Alhazov, Artiom and Freund, Rudolf and Ivanov, Sergiu},
  title   = {When catalytic {P} systems with one catalyst can be computationally complete},
  journal = {Journal of Membrane Computing},
  volume  = {3},
  pages   = {170--181},
  year    = {2021},
  doi     = {10.1007/s41965-021-00079-x}
}

@article{alhazov2021variants,
  author  = {Alhazov, Artiom and Freund, Rudolf and Ivanov, Sergiu and Verlan, Sergey},
  title   = {Variants of derivation modes for which catalytic {P} systems with one catalyst are computationally complete},
  journal = {Journal of Membrane Computing},
  volume  = {3},
  pages   = {233--245},
  year    = {2021},
  doi     = {10.1007/s41965-021-00085-z}
}

@article{busi2007divergence,
  author  = {Busi, Nadia},
  title   = {Using well-structured transition systems to decide divergence for catalytic {P} systems},
  journal = {Theoretical Computer Science},
  volume  = {372},
  pages   = {125--135},
  year    = {2007},
  doi     = {10.1016/j.tcs.2006.11.021}
}

@article{davis1961decision,
  author  = {Davis, Martin and Putnam, Hilary and Robinson, Julia},
  title   = {The decision problem for exponential {D}iophantine equations},
  journal = {Annals of Mathematics},
  volume  = {74},
  pages   = {425--436},
  year    = {1961}
}

@inproceedings{dufourd1998reset,
  author    = {Dufourd, Catherine and Finkel, Alain and Schnoebelen, Philippe},
  title     = {Reset nets between decidability and undecidability},
  booktitle = {Automata, Languages and Programming, ICALP 1998},
  series    = {Lecture Notes in Computer Science},
  volume    = {1443},
  pages     = {103--115},
  year      = {1998},
  doi       = {10.1007/BFb0055044}
}

@article{freund2005two,
  author  = {Freund, Rudolf and Kari, Lila and Oswald, Marion and Sos{\'\i}k, Petr},
  title   = {Computationally universal {P} systems without priorities: two catalysts are sufficient},
  journal = {Theoretical Computer Science},
  volume  = {330},
  pages   = {251--266},
  year    = {2005},
  doi     = {10.1016/j.tcs.2004.06.029}
}

@inproceedings{freund2013obtain,
  author    = {Freund, Rudolf and P{\u{a}}un, Gheorghe},
  title     = {How to obtain computational completeness in {P} systems with one catalyst},
  booktitle = {Machines, Computations and Universality, MCU 2013},
  series    = {Electronic Proceedings in Theoretical Computer Science},
  volume    = {128},
  pages     = {47--61},
  year      = {2013},
  doi       = {10.4204/EPTCS.128.13}
}

@inproceedings{freund2015power,
  author    = {Freund, Rudolf and Sos{\'\i}k, Petr},
  title     = {On the power of catalytic {P} systems with one catalyst},
  booktitle = {Membrane Computing, CMC 2015},
  series    = {Lecture Notes in Computer Science},
  volume    = {9504},
  pages     = {137--152},
  year      = {2015},
  doi       = {10.1007/978-3-319-28475-0_10}
}

@article{greibach1978remarks,
  author  = {Greibach, Sheila A.},
  title   = {Remarks on blind and partially blind one-way multicounter machines},
  journal = {Theoretical Computer Science},
  volume  = {7},
  pages   = {311--324},
  year    = {1978}
}

@article{ibarra2004catalytic,
  author  = {Ibarra, Oscar H. and Dang, Zhe and Egecioglu, Omer},
  title   = {Catalytic {P} systems, semilinear sets, and vector addition systems},
  journal = {Theoretical Computer Science},
  volume  = {312},
  pages   = {379--399},
  year    = {2004},
  doi     = {10.1016/j.tcs.2003.10.028}
}

@article{ibarra2006deterministic,
  author  = {Ibarra, Oscar H. and Yen, Hsu-Chun},
  title   = {Deterministic catalytic systems are not universal},
  journal = {Theoretical Computer Science},
  volume  = {363},
  pages   = {149--161},
  year    = {2006},
  note    = {Conference version: On deterministic catalytic systems, CIAA 2005, \url{https://doi.org/10.1007/11605157_14}}
}

@inproceedings{li2005signaling,
  author    = {Li, Cheng and Dang, Zhe and Ibarra, Oscar H. and Yen, Hsu-Chun},
  title     = {Signaling {P} systems and verification problems},
  booktitle = {Automata, Languages and Programming, ICALP 2005},
  series    = {Lecture Notes in Computer Science},
  volume    = {3580},
  pages     = {1462--1473},
  year      = {2005},
  doi       = {10.1007/11523468_118}
}

@article{matiyasevich1970enumerable,
  author  = {Matiyasevich, Yuri V.},
  title   = {Enumerable sets are {D}iophantine},
  journal = {Soviet Mathematics Doklady},
  volume  = {11},
  pages   = {354--358},
  year    = {1970}
}

@article{paun2000computing,
  author  = {P{\u{a}}un, Gheorghe},
  title   = {Computing with membranes},
  journal = {Journal of Computer and System Sciences},
  volume  = {61},
  pages   = {108--143},
  year    = {2000}
}

@inproceedings{sosik2003priorities,
  author    = {Sos{\'\i}k, Petr and Freund, Rudolf},
  title     = {{P} systems without priorities are computationally universal},
  booktitle = {Membrane Computing, WMC-CdeA 2002},
  series    = {Lecture Notes in Computer Science},
  volume    = {2597},
  publisher = {Springer},
  year      = {2003}
}

@article{freund2020derivation,
  author  = {Freund, Rudolf},
  title   = {How derivation modes and halting conditions may influence the computational power of {P} systems},
  journal = {Journal of Membrane Computing},
  volume  = {2},
  pages   = {14--25},
  year    = {2020},
  doi     = {10.1007/s41965-019-00028-9}
}

\end{document}